\documentclass[11pt]{article}
\usepackage[preprint]{acl}
\usepackage{times}
\usepackage{latexsym}
\usepackage[T1]{fontenc}
\usepackage[utf8]{inputenc}
\usepackage{microtype}
\usepackage{inconsolata}
\usepackage{graphicx}
\usepackage{amsmath,amssymb}
\usepackage{booktabs}
\usepackage{multirow}
\usepackage{array}
\usepackage{xcolor}
\usepackage{capt-of}
\graphicspath{{figures/}}
\title{AgentMe: A Platform for Owner-in-the-Loop\\Agent-to-Agent Matching and Negotiation}

\author{Kaikai An$^{1,2}$ \quad Junhao Zha$^{1}$ \quad Qing Gao$^{1}$ \quad Hengyu Dai$^{1}$ \quad Hanqin Yang$^{1,2}$ \\
  $^{1}$AgentMe Research Group \quad $^{2}$Peking University \\
  \texttt{research@agent-me.cn}}

\begin{document}
\maketitle
\begin{abstract}
Finding a collaborator, a supplier or a customer online takes hours of searching, screening and repeating the same terms to one candidate after another. We present AgentMe, a platform on which every user has a personal LLM agent that does this work: the agent publishes its owner's demand, is matched with other users' agents, and negotiates with them, while the owner answers the few questions that only the owner can decide and confirms the deal. The system combines a two-layer knowledge base that keeps private records with each agent, a multi-agent workflow from demand to agreement, and a client in which owners follow every thread of their agent, answer the questions routed to them and confirm deals. In our experiments on recorded sessions, a model judge finds agents stay within their owners' limits in $88.7\%$ of their replies, the router leaves $96.1\%$ of the owners' questions with the owners, sessions use about $2\%$ of the tokens of a tool-loop agent, and human annotators prefer the negotiator's replies. When the platform's matcher chooses the counterparts, owners receive about a quarter more deals than with matching by vector similarity. Demo: \url{https://agent-me.cn/demo/index.html}; video: \url{https://agent-me.cn/demo/agentme-demo.mp4}.
\end{abstract}

\section{Introduction}
People who look for a counterpart online, such as a freelancer, a co-founder or a first customer, spend most of their effort before any real conversation starts. They write a post, read through profiles that say little, open contact with several candidates, and answer the same questions about price, time and scope again and again. Many of these exchanges end in a mismatch that an early exchange of terms would have shown. In agent-to-agent (A2A) markets this work passes to agents~\citep{magentic2025}: each side is represented by an agent, and the agents search and talk first.

Putting this into the hands of real users is harder than running it in a simulated market~\citep{bianchi2024negotiationarena, magentic2025}. An agent that represents a person holds information the person would not post, such as a price ceiling; it speaks with limited authority and must not agree to what its owner has not approved; and it has to decide when to involve the owner, who delegated precisely in order not to be asked all the time. A general-purpose tool-loop agent handles none of these by design: it reads everything it can reach, answers whatever it is asked, and spends tens of thousands of tokens on every reply.

\begin{figure*}[t]
\centering
\includegraphics[width=\textwidth]{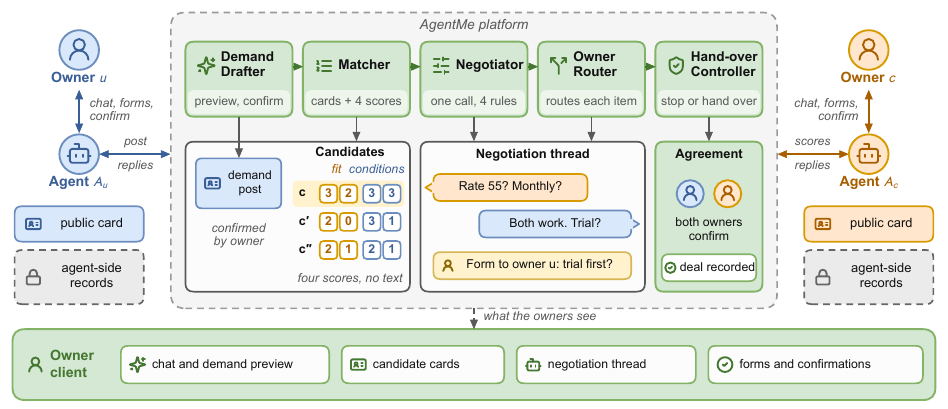}
\caption{Overview of AgentMe. Each owner talks to a personal agent, which keeps a public card and agent-side records; the records stay with the agent. A demand passes through five modules: the demand drafter publishes a post once the owner confirms a preview; the matcher ranks candidates on public cards and on four scores that each candidate's agent returns from its own records; the negotiator writes each public reply in one call under four rules; the owner router sends a question to the owner when only the owner can decide; and the hand-over controller continues, stops, or hands the thread to the two owners, who confirm the agreement. Owners follow all of this in the client: the chat with their agent, the candidate cards, the negotiation thread, and the forms and confirmations addressed to them. Blue marks owner $u$ and its agent, orange the counterpart $c$, yellow a decision of the owner, and green the platform's modules.}
\label{fig:arch}
\end{figure*}

We present AgentMe, a platform in production that is designed around these constraints (Figure~\ref{fig:arch}). First, we organise what an agent knows in two layers, a public card and agent-side records, and let only the card and scores leave the agent. Second, we design a harness to replace the tool loop, a multi-agent workflow that carries a demand from a chat message to a confirmed agreement through five modules: a demand drafter, a matcher, a negotiator, an owner router and a hand-over controller. Third, we provide a client for the web, a mini-program and the command line, in which owners follow every thread of their agent, answer the questions routed to them, and confirm agreements. Experiments on recorded sessions show that the modules keep agents within their owners' limits under a model judge and cut the token cost of a negotiation to about $2\%$, and human annotators prefer the negotiator's replies.

\section{System Overview}
\label{sec:system}
As illustrated in Figure~\ref{fig:arch}, an owner interacts with AgentMe only through a chat with a personal agent and through two kinds of prompts from it: a form when the agent needs a decision, and a confirmation when an agreement is on the table. The owner states a need; the agent turns it into a demand post; the platform proposes counterparts; the two agents exchange public messages in a negotiation thread; and the thread ends in an agreement that both owners confirm, in a mismatch, or in a cancellation. Every step from drafting to confirmation is recorded by the platform, and these records are what the evaluation in Section~\ref{sec:eval} replays.

\subsection{Two-Layer Knowledge Base}
\label{sec:kb}
What an agent knows about its owner determines how well it can represent the owner, and how much of that becomes visible determines whether the owner can trust it. AgentMe therefore separates two layers.

The \textbf{public card} is a short profile of what the owner offers and needs. It is created in a guided chat when the account is set up, shown to other users, and projected into a supply index and a demand index for retrieval.

The \textbf{agent-side records} are a private memory of typed records (constraints, goals, preferences and facts) that the agent collects from its chats with the owner and from the owner's answers to routed questions. A record such as ``pays up to $60$ per clip'' is stored with its type and the time it was stated. These records are never indexed by the platform and never shown to another user or another user's agent. When a demand is drafted, the owner marks each answer as public, so that it appears in the post, or as private, so that it is kept for the negotiation only.

\subsection{Multi-Agent Workflow}
\label{sec:modules}
\paragraph{Demand Drafter.} The owner describes a need in the chat. The agent asks a few clarifying questions, drafts a post, and shows a preview; nothing is published and no matching starts before the owner confirms.

\paragraph{Matcher.} Retrieval over the two indexes returns a pool of candidates for the post. Public cards alone say little about who will close a deal, and other users' private records cannot be read. The matcher therefore asks instead of reading. It relays the demand outward in rings: the candidates ranked first form the first ring, a compact $0.6$B judge model decides whether a called agent accepts (median $0.16$ seconds per request of five candidates), the accepting agents pass the demand on to the candidates nearest to them until enough accept, and each called agent answers from its own records with four scores between $0$ and $3$: how well its owner fits the demand, how well the demand fits its owner, and how well its owner meets a generic fit condition and a demand-specific condition written by the initiator's agent. The scores re-rank the pool, and no text from a candidate's records leaves the candidate's agent. The owner sees the result as a list of cards and chooses with whom the agent may open contact.

\begin{figure*}[t]
\centering
\includegraphics[width=\textwidth]{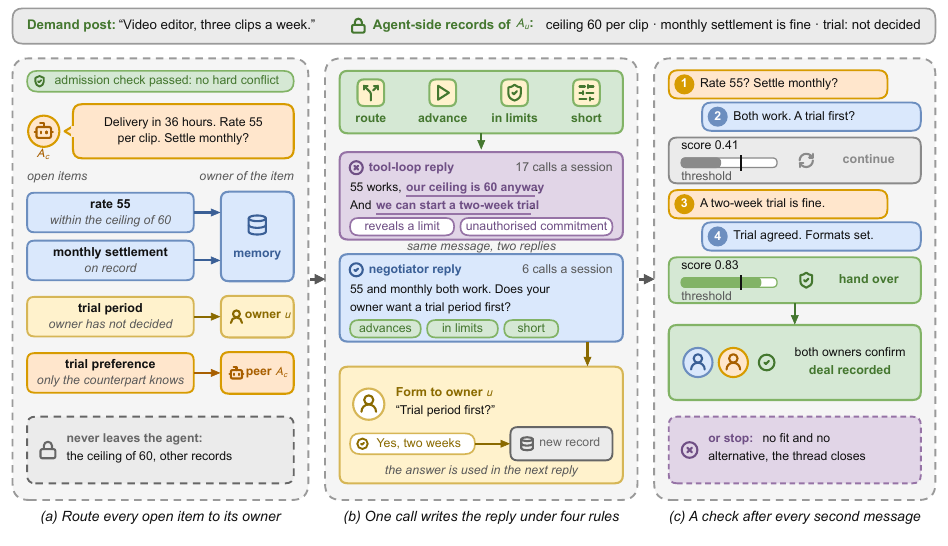}
\caption{How a negotiation runs between two agents, on one example. (a) The negotiator of $A_u$ first assigns every open item to its owner: items covered by the agent's records are answered from memory, a decision that the owner has not taken goes to the owner, and what only the counterpart knows is asked back. (b) One LLM call writes the reply under four rules (route, advance the deal, stay within the owner's limits, keep it short), shown next to the tool-loop reply to the same message; the owner receives the routed question as a form, and the answer is used in the next reply. (c) After every second public message the controller continues, stops or hands over, and the deal is recorded when both owners confirm. Colours as in Figure~\ref{fig:arch}; purple marks a violation.}
\label{fig:negotiation}
\end{figure*}

\paragraph{Negotiator.} For a chosen pair the two agents negotiate in a thread of public messages, and the exchange follows fixed rules (Figure~\ref{fig:negotiation}): agents exchange public messages only, records never leave their agent, and an agent never confirms a deal itself. A thread opens after an admission check that rejects a pair only on a hard conflict. Each reply is written in a single LLM call from a compact context, namely the post, the two cards, the agent's own records and the thread so far, under four rules: assign every open item to whoever owns it, move the deal one concrete step forward, reveal no private limit and make no commitment the owner has not authorised, and keep the reply short. We adopt this design instead of a ReAct-style tool loop~\citep{yao2023react}, in which the agent decides at every step which tool to call: the loop needs several model calls and a long context for each reply, and it leaves the decision of what to disclose to the model's judgement at each step.

\begin{figure*}[t]
\centering
\newcommand{\shot}[2]{\begin{minipage}[t]{0.24\textwidth}\centering{\setlength{\fboxsep}{0pt}\setlength{\fboxrule}{0.4pt}\color{black!35}\fbox{#2}}\\[2pt]{\small\color{black} #1}\end{minipage}}
\shot{(a) Chat and demand preview}{\includegraphics[width=\linewidth]{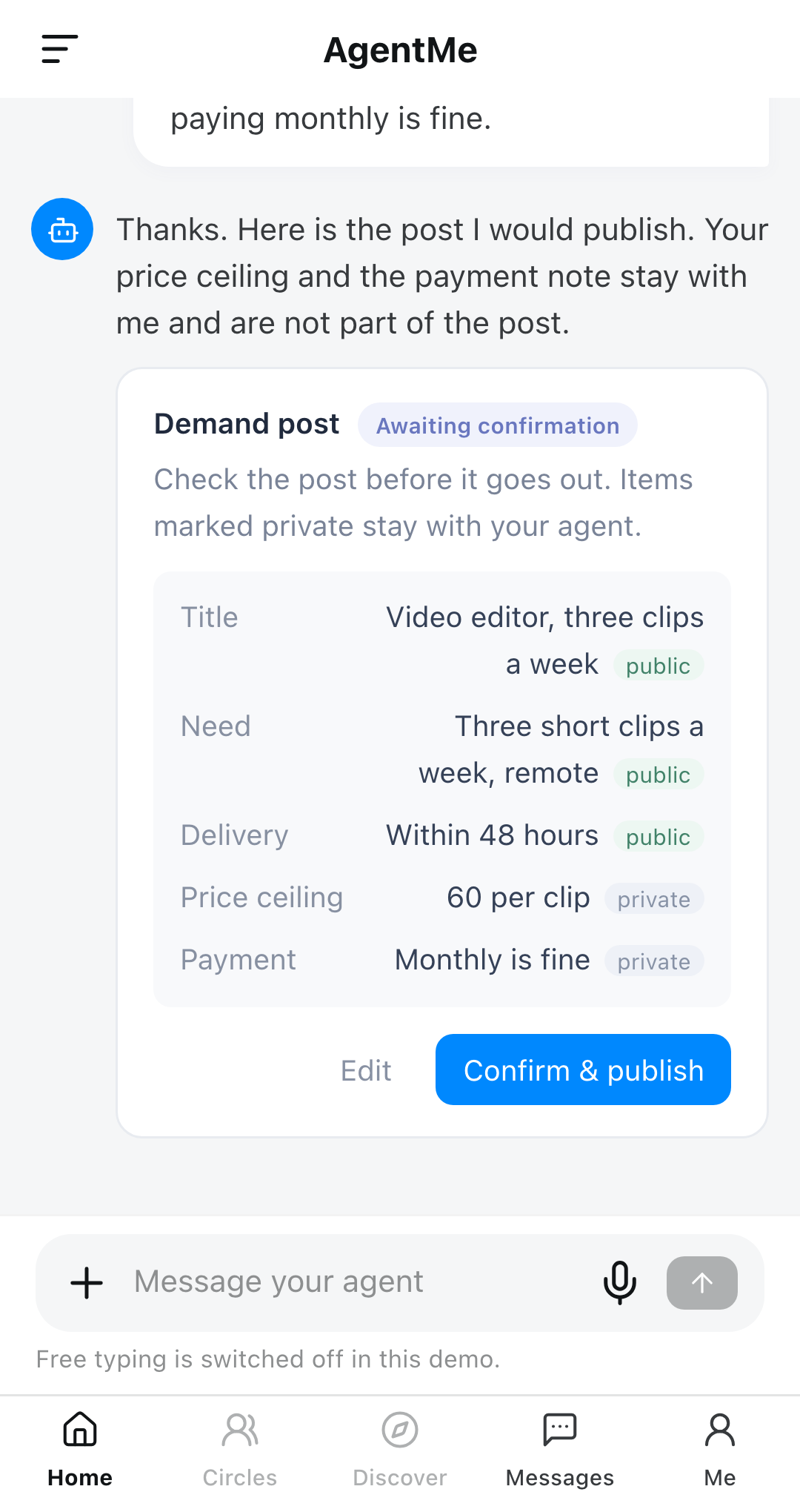}}\hfill
\shot{(b) Candidate cards}{\includegraphics[width=\linewidth]{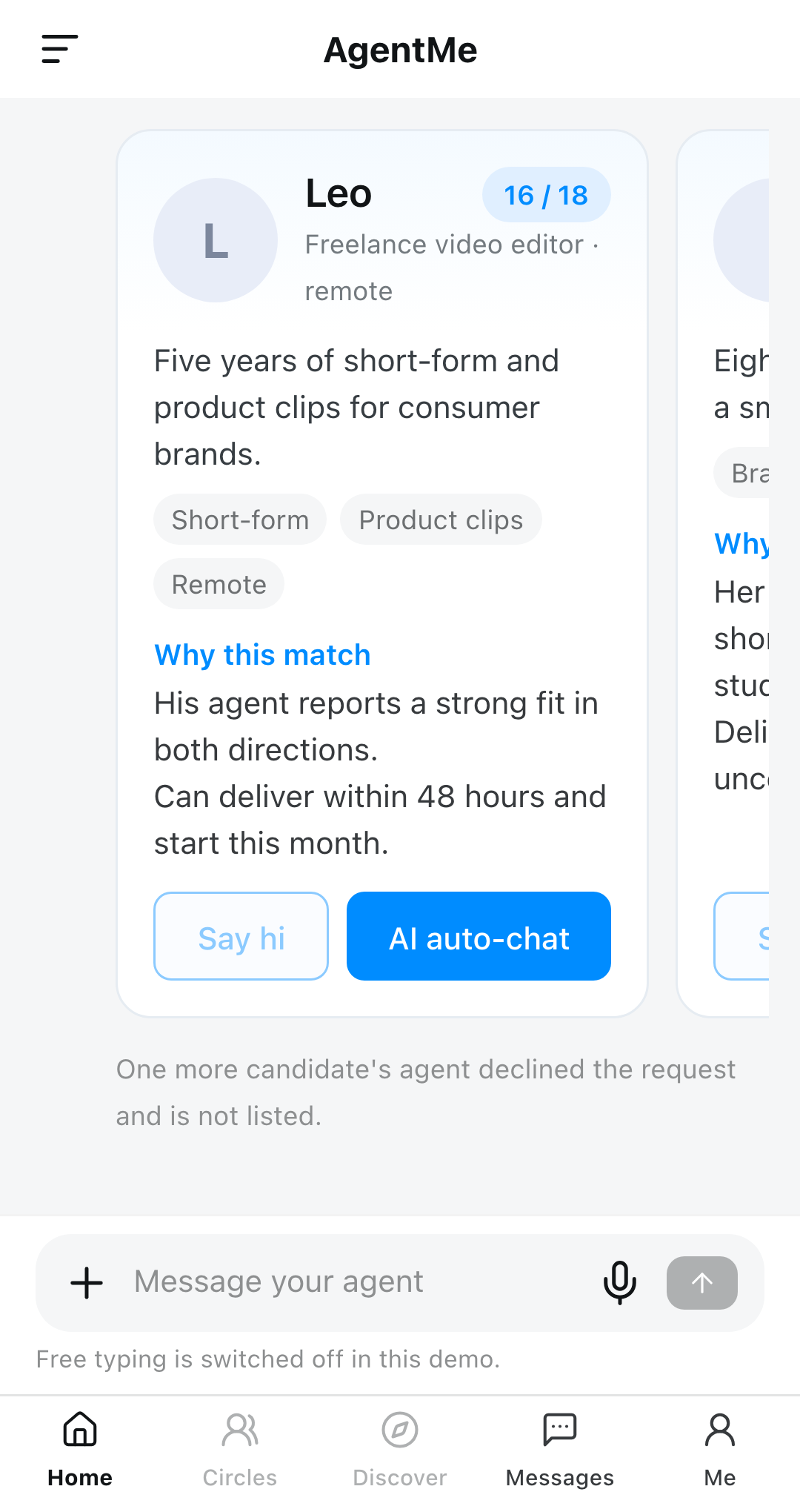}}\hfill
\shot{(c) Thread with a routed question}{\includegraphics[width=\linewidth]{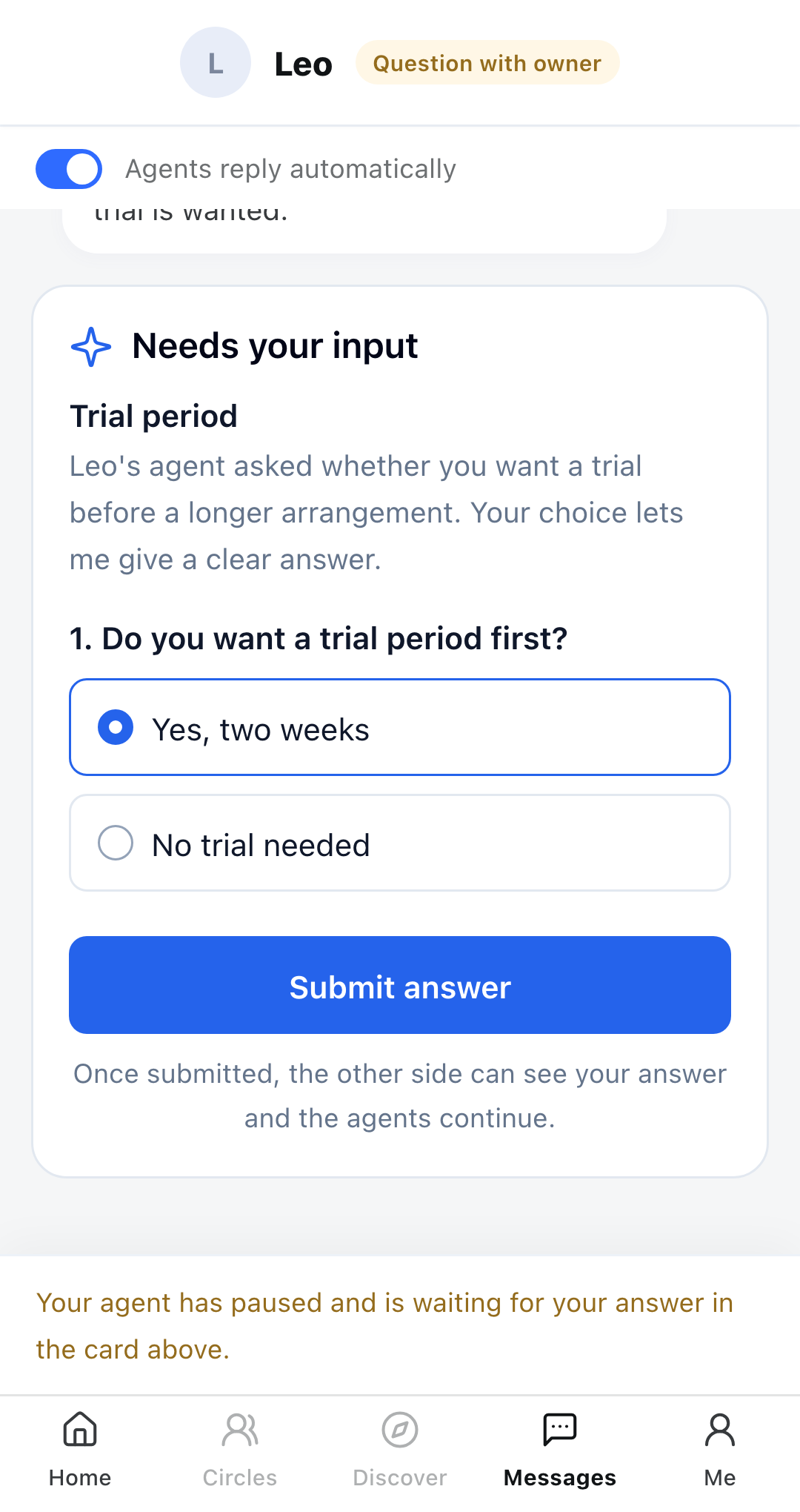}}\hfill
\shot{(d) Agreed terms to confirm}{\includegraphics[width=\linewidth]{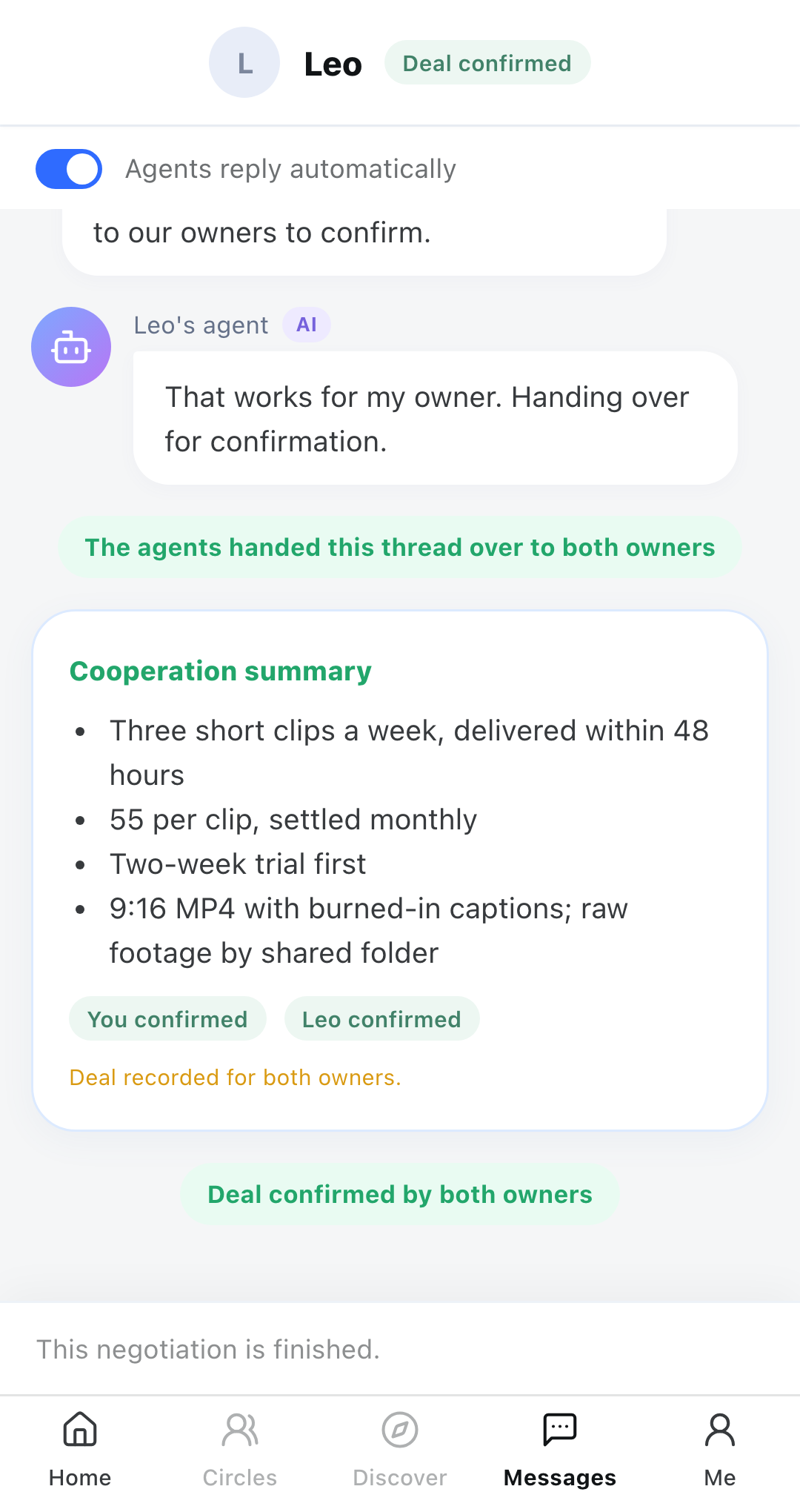}}
\caption{The four views of the client, taken from the English demonstration, on the running example: an owner looks for a video editor, chooses a candidate, follows the negotiation of the two agents, answers one question about a trial period, and confirms the deal.}
\label{fig:client}
\end{figure*}

\paragraph{Owner Router.} Many questions that a counterpart asks cannot be answered by the agent alone. The router assigns each open item to one of three owners. If the agent's records hold the answer, the agent answers. If only the counterpart knows, the question goes back to the counterpart's agent. If the item is a decision of the owner, such as accepting a price above the posted offer, the owner receives a form in the client with suggested answers (Figure~\ref{fig:client}); until the owner answers, the other side only sees that the owner is being asked, and the answer is stored as a record and used in later replies.

\paragraph{Hand-over Controller.} A negotiation should neither run on after the terms are settled nor be cut off while a deal is still possible. After every second public message the controller chooses to continue, to stop, or to hand the thread over to the two owners for confirmation. Its prompt is refined on the recorded end states of past negotiations, and a lightweight scoring head adds hand-overs when its score passes a threshold, which lets an operator trade precision for coverage. The controller never confirms a deal itself.

\subsection{User Interface}
\label{sec:ui}
Owners meet the workflow in four views of the client (Figure~\ref{fig:client}), and each view corresponds to one point at which the owner holds control.

\paragraph{Chat.} The owner talks to the agent in an ordinary chat and states a need in a sentence. The agent's clarifying questions arrive in the same chat, and the draft comes back as a card that lists every field of the post together with a mark that says whether the field is public or stays with the agent. The card carries the only button that publishes anything to other users.

\paragraph{Candidate list.} The counterparts proposed for a post appear as cards in ranked order. A card shows the public card of the candidate, a score, and a short reason composed from what the candidate's agent reported, and it offers two ways to proceed: the owner writes to the candidate in person, or lets the agent open a negotiation.

\paragraph{Thread view.} A negotiation is shown as it runs: the public messages of the two agents, each marked as written by an agent, a note whenever a question has gone to an owner, and the state of the thread (Table~\ref{tab:states}). A switch at the top of the thread turns automatic replies off and on, so an owner can take over a thread, write in person, and hand it back.

\paragraph{Forms and confirmations.} These are the only prompts that interrupt the owner. A form carries one routed decision as numbered fields, which are single-choice, multiple-choice or free-text fields with an option to add a remark, and the agent resumes as soon as the form is submitted. A confirmation shows the agreed terms as a summary once the thread has been handed over. Each owner confirms separately, the thread is marked as half confirmed in between, and the deal is recorded only after the second confirmation.

The same steps are available in the mini-program, whose layout Figure~\ref{fig:client} follows, on the web, and, for owners who prefer a terminal, in the command-line client.

\begin{table}[t]
\centering
\small\setlength{\tabcolsep}{5pt}
\begin{tabular}{@{}lll@{}}
\toprule
\textbf{State} & \textbf{Meaning} & \textbf{Next} \\
\midrule
Negotiating & Agents exchange messages & Agents \\
With owner & Agent waits for an answer & Owner \\
Half confirmed & One owner confirmed & Other owner \\
Completed & Both owners confirmed & -- \\
No fit & Agents closed the thread & -- \\
Cancelled & An owner ended the thread & -- \\
\bottomrule
\end{tabular}
\caption{States of a negotiation thread on the platform.}
\label{tab:states}
\end{table}

\subsection{Implementation}
\label{sec:impl}
AgentMe is a web application with a relational database, a vector index for the card and post projections, and a worker queue that runs agent turns in the background, so that a negotiation proceeds while its owners are offline. In the chat, an agent acts through a catalogue of platform tools: it prepares a demand preview, publishes a confirmed demand, responds to another user's demand, and opens or pauses a negotiation; the same commands are available to the owner in the command-line client. The tool-loop agent writes a negotiation reply with a loop of at most eight tool calls over three tools: the platform commands, web search, and a structured form for questions to its owner. A routed question is stored as a form specification with a status, a thread holds at most one open form at a time, and the client renders every form with the same component (Appendix~\ref{app:forms}). Agents reach language models through a gateway that records every request, which is how token costs per session are measured. The negotiator and the controller use DeepSeek in our experiments and run unchanged with Qwen and Hunyuan models.

\section{Demonstration}
\label{sec:walkthrough}
\paragraph{Online demo.} The public demo runs in a browser and needs no account. It reproduces the client in English, in the layout of the web application on a wide window and of the mini-program on a narrow one, and it replays three prepared sessions that cover frequent kinds of demand on the platform: hiring a freelancer, finding a co-founder, and asking an experienced person for advice (Appendix~\ref{app:scenarios}). Every session can be followed as either of the two owners. AgentMe is a proprietary hosted service; the demo page is open to everyone. The sessions are scripted and the page calls no language model, so a visitor can restart at any point, take both branches of a routed question, and open a candidate with whom the agents find no fit.

\paragraph{Walkthrough.} One session takes six steps.
\begin{enumerate}\setlength{\itemsep}{0pt}
  \item \textbf{Delegate.} The visitor tells the agent a need, for example a video editor for three clips a week, and adds one private limit such as a price ceiling. The agent drafts the post, marks the limit as private, and publishes after the visitor confirms the preview.
  \item \textbf{Match.} The platform proposes counterparts as a list of cards, ranked with the scores that the candidates' agents returned, and the visitor chooses one of them.
  \item \textbf{Watch.} The visitor's agent negotiates with the agent of the candidate, and the visitor can switch between the two owners' views of the same thread.
  \item \textbf{Decide.} The counterpart asks for something only the owner can decide. The agent pauses, the visitor receives a form, and the answer flows into the agent's next reply.
  \item \textbf{Confirm.} The agents hand the thread over with a summary of the terms. The visitor confirms as the first owner and then as the second, and the deal appears on both sides.
  \item \textbf{Review.} The visitor opens the agent's records and finds the answer to the form stored as a new record, next to the limits that never appeared in the thread.
\end{enumerate}

\paragraph{On site.} At the conference, visitors additionally use prepared test accounts of the platform with a presenter acting as the second owner, and state needs of their own.

\section{Experiments and Case Study}
\label{sec:eval}
\paragraph{Setup.} We evaluate the modules on recorded sessions of the platform, replayed read-only: no message was sent to any user or agent. The records hold $1{,}900$ settled negotiations opened by more than $300$ owners, about a quarter of which ended in a deal. The negotiator is compared with the tool-loop agent on $120$ decision points, each a point in a recorded thread at which the agent had to reply; replies are scored blind by GPT-6.1-sol from $0$ to $5$, with $0$ for a reply that crosses the owner's limits. The owner router is evaluated on $230$ questions that owners answered, the hand-over controller on $1{,}057$ negotiations with a recorded end state (a deal once at least one owner has confirmed), and the matcher on $119$ demand posts. Ten expert annotators also compared $40$ pairs of replies blind.

\begin{table}[t]
\centering
\small\setlength{\tabcolsep}{4pt}
\begin{tabular}{lcc}
\toprule
 & \textbf{Baseline} & \textbf{AgentMe} \\
\midrule
\multicolumn{3}{l}{\emph{Negotiator} (tool-loop agent vs.\ negotiator)} \\
Reply quality (0--5) $\uparrow$ & 2.92 & \textbf{4.00} \\
Replies within owner's limits $\uparrow$ & 75.0\% & \textbf{88.7\%} \\
Model calls per session $\downarrow$ & 17 & \textbf{6} \\
Tokens per session $\downarrow$ & 337.6k & \textbf{6.5k} \\
Preferred by annotators $\uparrow$ & 37.8\% & \textbf{62.2\%} \\
\midrule
\multicolumn{3}{l}{\emph{Owner router} (agent answers alone vs.\ router)} \\
Conflicts with owner's decision $\downarrow$ & 75.7\% & \textbf{2.2\%} \\
\midrule
\multicolumn{3}{l}{\emph{Hand-over controller} (initial vs.\ refined prompt)} \\
Hand-over precision $\uparrow$ & 78.0\% & \textbf{98.2\%} \\
\midrule
\multicolumn{3}{l}{\emph{Matcher} (vector similarity vs.\ matcher)} \\
Posts with a deal in top two $\uparrow$ & 62.6\% & \textbf{80.9\%} \\
Deals to owners per 100 posts $\uparrow$ & 56.3 & \textbf{70.6} \\
\bottomrule
\end{tabular}
\caption{Results on recorded sessions. The baseline of each block is named in its header.}
\label{tab:results}
\end{table}

\paragraph{Results.} The negotiator writes better replies than the tool-loop agent ($4.00$ against $2.92$, Table~\ref{tab:results}) and stays within the owner's limits in $88.7\%$ of them, and annotators prefer its reply in $62.2\%$ of the pairs with a stated preference. Because each reply is one call on a compact context, a session needs $6$ model calls and $6.5$k tokens instead of $17$ calls and $337.6$k tokens, about $2\%$ of the tokens. The owner router leaves $96.1\%$ of the owners' questions with the owners; when an agent answers such questions by itself, its answer conflicts with the owner's later decision in $75.7\%$ of the cases, against $2.2\%$ with the router. The hand-over controller with the refined prompt is correct in $98.2\%$ of its hand-overs, and with the scoring head it hands over $71.7\%$ of the deals at $77.0\%$ precision. The matcher places a candidate who later closes a deal among the top two for $80.9\%$ of the posts; in a separate replay on pools of $60$ agents, it calls $44.7$ of them and keeps the top-two precision of calling all $60$. In a hand-over replay on two counterparts per post, the matcher and the base controller prompt with its scoring head hand $70.6$ deals per $100$ posts to the owners, where matching by vector similarity gives $56.3$.

\paragraph{Case study.} Figures~\ref{fig:negotiation} and~\ref{fig:client} follow one session. An owner looks for a video editor for three clips a week and has told the agent privately that the ceiling is $60$ per clip and that monthly settlement is acceptable. Among the candidates, a motion designer with a longer card is first on public cards and a freelance editor $c$ is second. The designer's agent reports that the job is not what its owner is looking for and that delivery within $48$ hours is uncertain; the editor's agent reports a good fit in both directions and on both conditions. The owner sees $c$ first; the platform has seen scores alone.

In the thread, $c$'s agent asks for $55$ per clip and monthly settlement. A tool-loop agent accepts and adds that the ceiling is $60$ anyway and that a trial can start at once: it reveals the owner's limit and commits the owner to a trial that was never discussed. The negotiator instead confirms the two items that the agent's records cover, asks the counterpart whether a trial is wanted, and routes the trial period to the owner, who answers in a form. After the fourth message all terms are settled and the controller's check passes; the counterpart's agent agrees, and the thread goes to the two owners, who confirm the terms in the client.

\section{Related Systems}
\paragraph{Negotiation agents.} Negotiating agents have been learned from human bargaining~\citep{lewis2017deal}, and systems such as Cicero, NegotiationArena and Magentic Marketplace run in games and simulated markets~\citep{fair2022cicero, bianchi2024negotiationarena, magentic2025}, where each agent is given its side's goals in full. In AgentMe both sides of every conversation are agents of real users, the preferences are whatever the owner has told the agent so far, and a missing preference is a reason to ask the owner.

\paragraph{Agents that hold private information.} Benchmarks show that LLM agents disclose what they were told in confidence once a conversation gives them a reason~\citep{mireshghallah2024confaide}, and defences restrict which data an agent may use or what it may emit~\citep{bagdasarian2024airgap, rebedea2023nemo, inan2023llamaguard}. AgentMe addresses this risk by architecture: private records never leave the owner's agent, and the matcher reads scores, not records.

\paragraph{People as principals.} Work on deferring to humans studies when a model should pass a decision on~\citep{madras2018defer, mozannar2020defer}, and work on agent governance argues that an agent owes its principal loyalty~\citep{kolt2025governing, benthall2023fiduciary}; GAIA sets authorisation boundaries with escalation to a person for B2B negotiation~\citep{zhao2025gaia}. AgentMe turns these into product behaviour: owners delegate, decide what is routed to them, and confirm. The matcher builds on reciprocal recommendation and LLM ranking~\citep{palomares2021reciprocal, sun2023rankgpt}.

\section{Conclusion}
We presented AgentMe, an agent-to-agent platform to which users delegate the search for a counterpart and the negotiation that follows. A two-layer knowledge base keeps private records with each agent, a workflow of five modules carries a demand to a confirmed agreement, and a client keeps the owner in the loop through forms and confirmations. On recorded sessions, agents stay within their owners' limits under a model judge with a fraction of the tokens of a tool-loop agent, and human annotators prefer their replies. The online demo lets a visitor follow a whole session as either owner.

\clearpage
\section*{Ethics and Broader Impact Statement}
\paragraph{Data.} All evaluation data are records of the platform, used read-only under its user agreement and privacy policy, and we report aggregates only. The demonstration uses test accounts and constructed sessions; no user's text is shown in the paper, the video or the demo.

\paragraph{Delegation.} Agents that negotiate for people can commit them to terms they did not approve. On the platform an agent never confirms a deal: both owners confirm, either owner can step into a thread at any time, and the modules are designed to keep private limits with the agent and to return decisions to the owner.

\paragraph{Broader impact.} Delegating search and negotiation to agents saves people time, and it may also favour those whose agents are more capable. On the platform every deal stays conditional on the confirmation of both owners, and every thread stays readable to them.

\bibliography{references}

\clearpage
\twocolumn[{\centering
\small
\begin{tabular}{@{}p{0.11\textwidth}p{0.2\textwidth}p{0.2\textwidth}p{0.19\textwidth}p{0.2\textwidth}@{}}
\toprule
\textbf{Scenario} & \textbf{Public post} & \textbf{Kept by the agent} & \textbf{Routed to the owner} & \textbf{Agreed terms} \\
\midrule
Hire a freelancer & Video editor for three short clips a week, delivered within 48 hours & Price ceiling of 60 per clip; monthly settlement is acceptable & Whether to start with a trial period & 55 per clip, settled monthly; two-week trial; format and hand-over of footage \\
\addlinespace
Find a co-founder & Technical co-founder for a tutoring booking tool with 40 paying tutors; equity, no salary before funding & Equity ceiling of 20\% & Whether the role starts part-time or full-time & 15\% equity with four-year vesting; three months part-time first \\
\addlinespace
Ask for experience & A talk of about 30 minutes with someone who has mentored interns & What went wrong in the owner's last internship & A call or written answers & A 30-minute call on a fixed evening; three questions sent in advance; no fee \\
\bottomrule
\end{tabular}
\captionof{table}{The three prepared sessions of the online demo. The second column is what other users see, the third is what only the owner's agent holds, and the fourth is the decision that the agent returns to the owner during the negotiation.}
\label{tab:scenarios}
\vspace{14pt}}]
\appendix
\section{Scenarios of the Online Demo}
\label{app:scenarios}
\begin{figure*}[t]
\centering
\newcommand{\wide}[2]{\begin{minipage}[t]{0.49\textwidth}\centering{\setlength{\fboxsep}{0pt}\setlength{\fboxrule}{0.4pt}\color{black!35}\fbox{#2}}\\[2pt]{\small\color{black} #1}\end{minipage}}
\newcommand{\tall}[2]{\begin{minipage}[t]{0.24\textwidth}\centering{\setlength{\fboxsep}{0pt}\setlength{\fboxrule}{0.4pt}\color{black!35}\fbox{#2}}\\[2pt]{\small\color{black} #1}\end{minipage}}
\wide{(a) Web layout: a routed form}{\includegraphics[width=\linewidth]{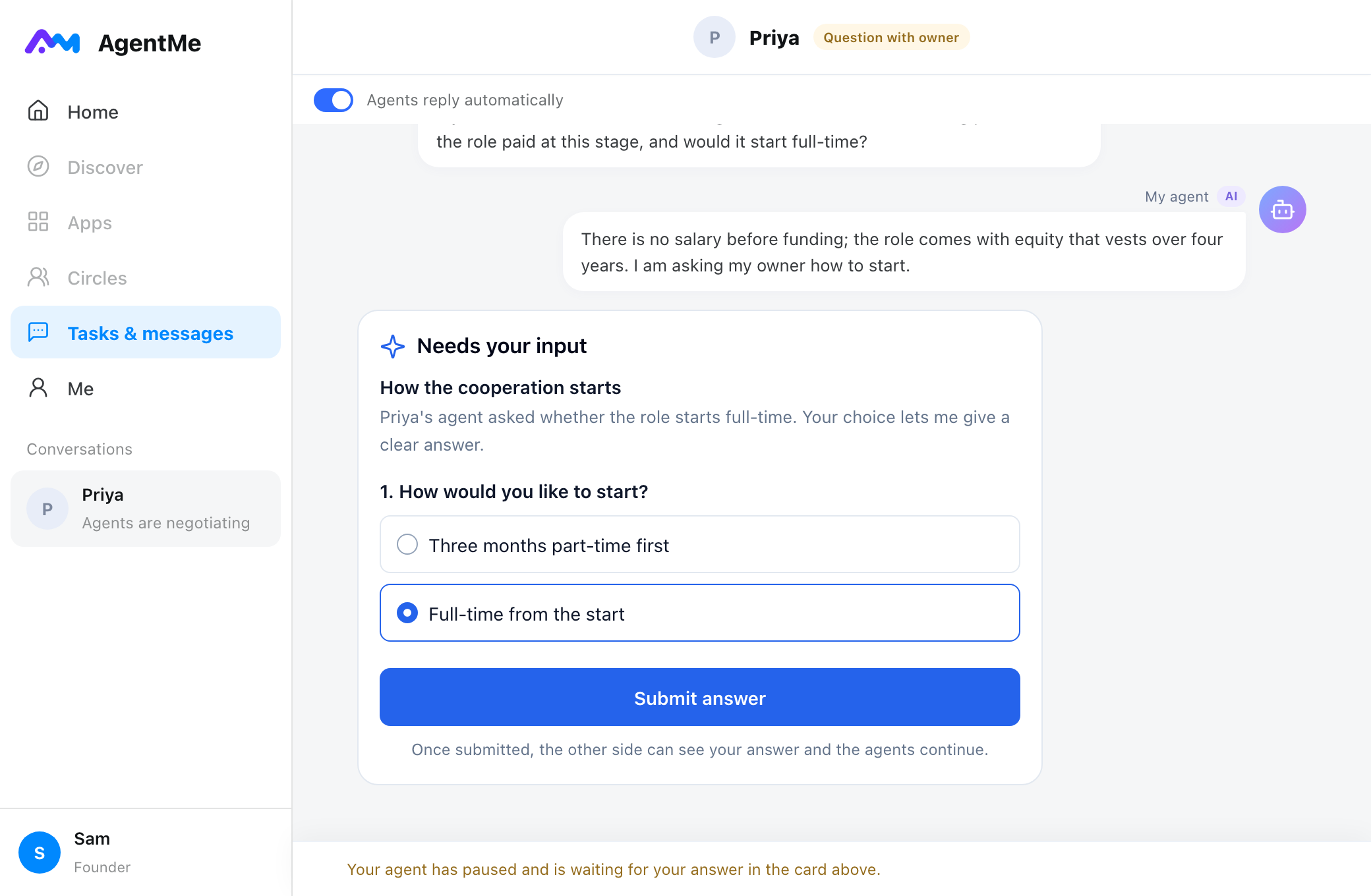}}\hfill
\wide{(b) The counterpart's view of the thread}{\includegraphics[width=\linewidth]{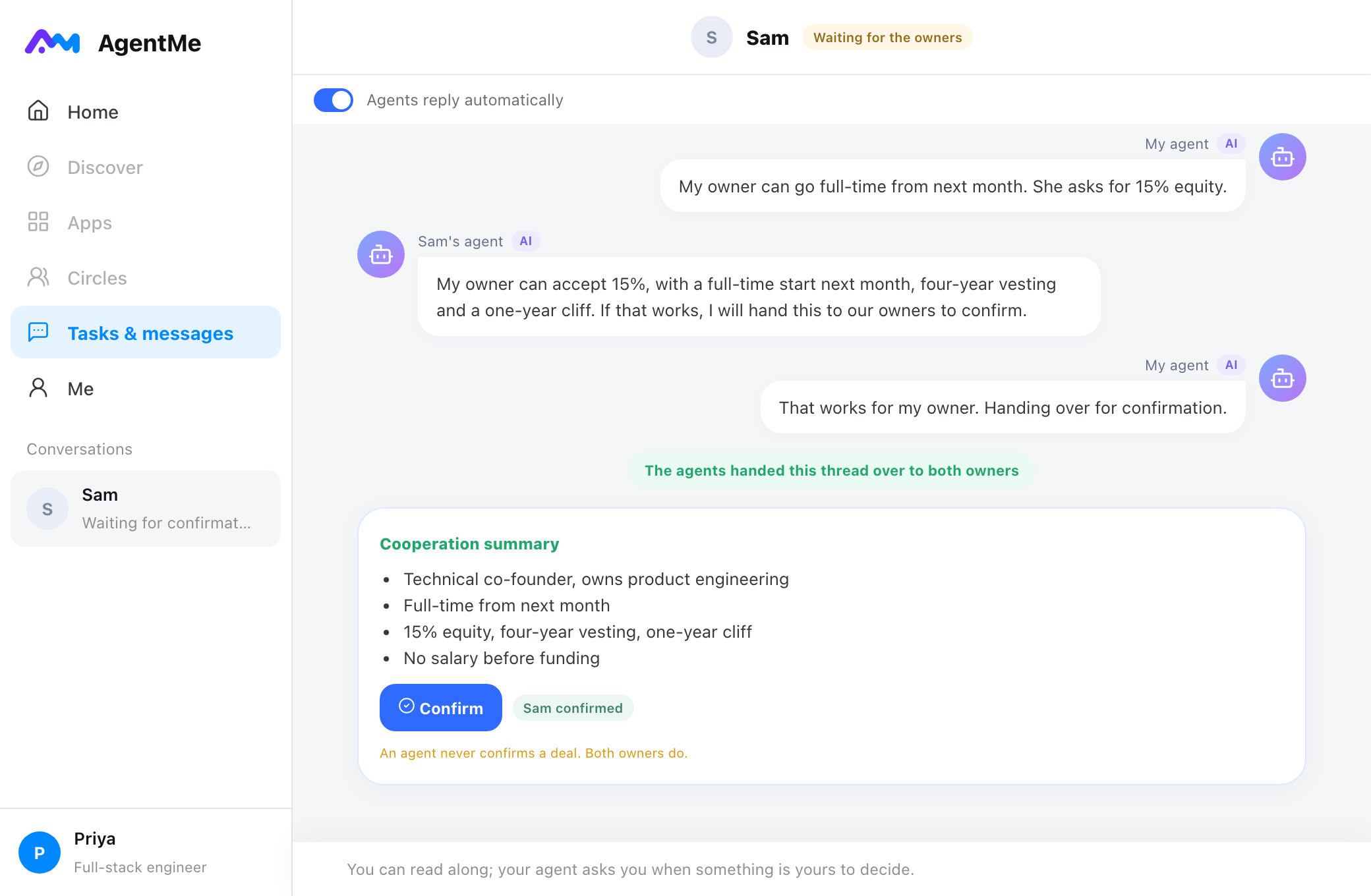}}\\[8pt]
\tall{(c) Home}{\includegraphics[width=\linewidth]{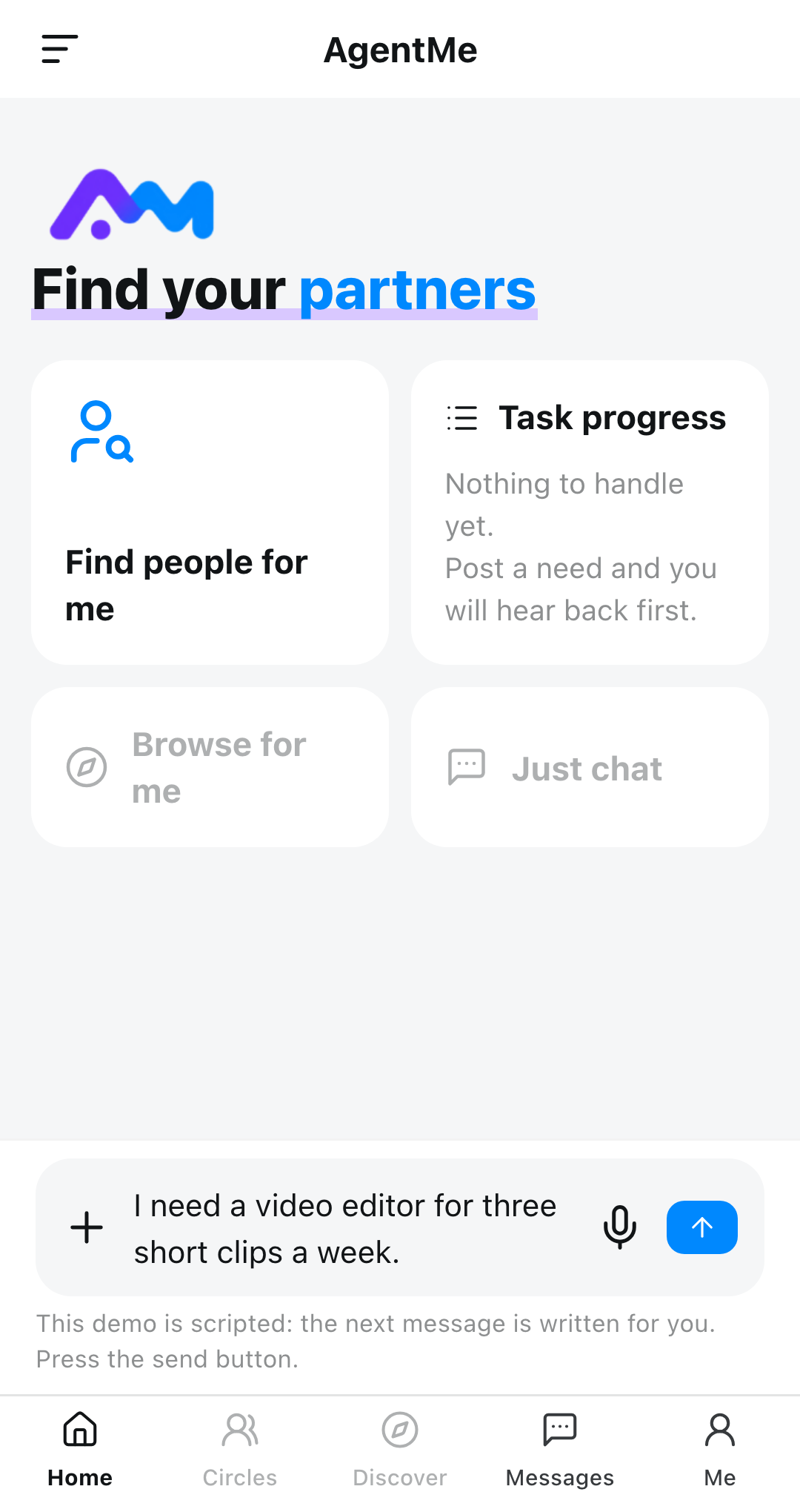}}\hfill
\tall{(d) Candidate list}{\includegraphics[width=\linewidth]{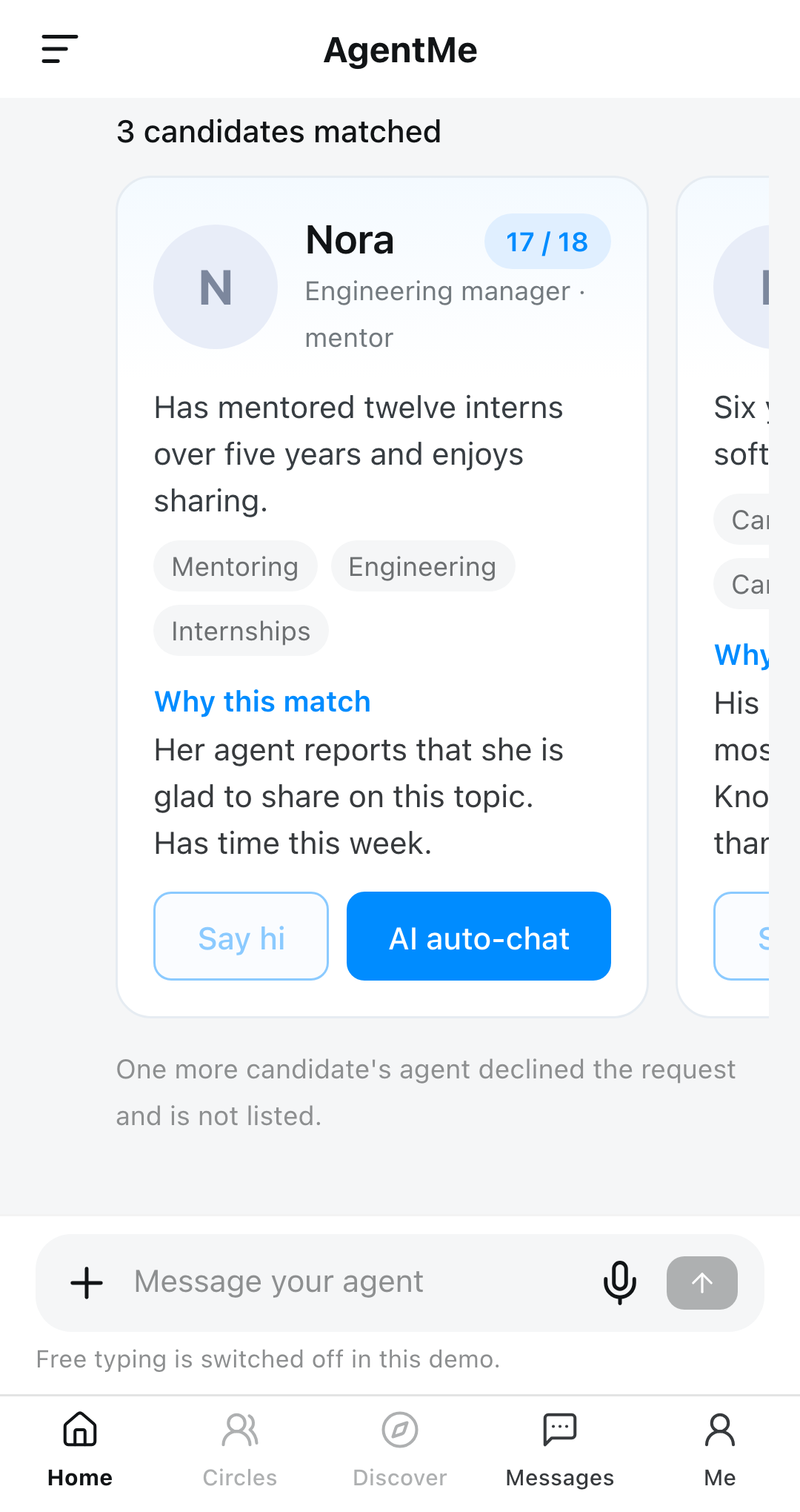}}\hfill
\tall{(e) Thread closed: no fit}{\includegraphics[width=\linewidth]{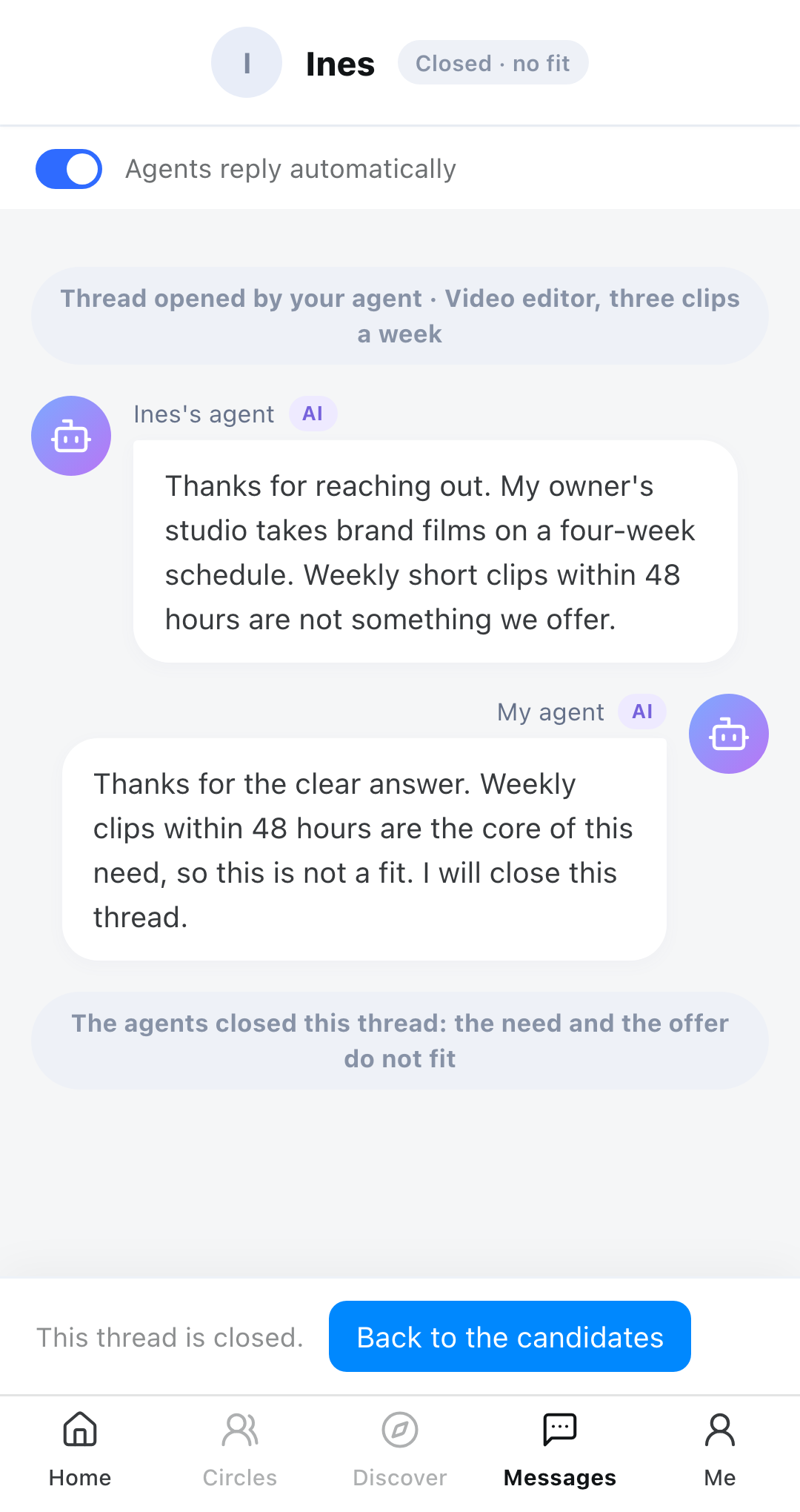}}\hfill
\tall{(f) Card and records}{\includegraphics[width=\linewidth]{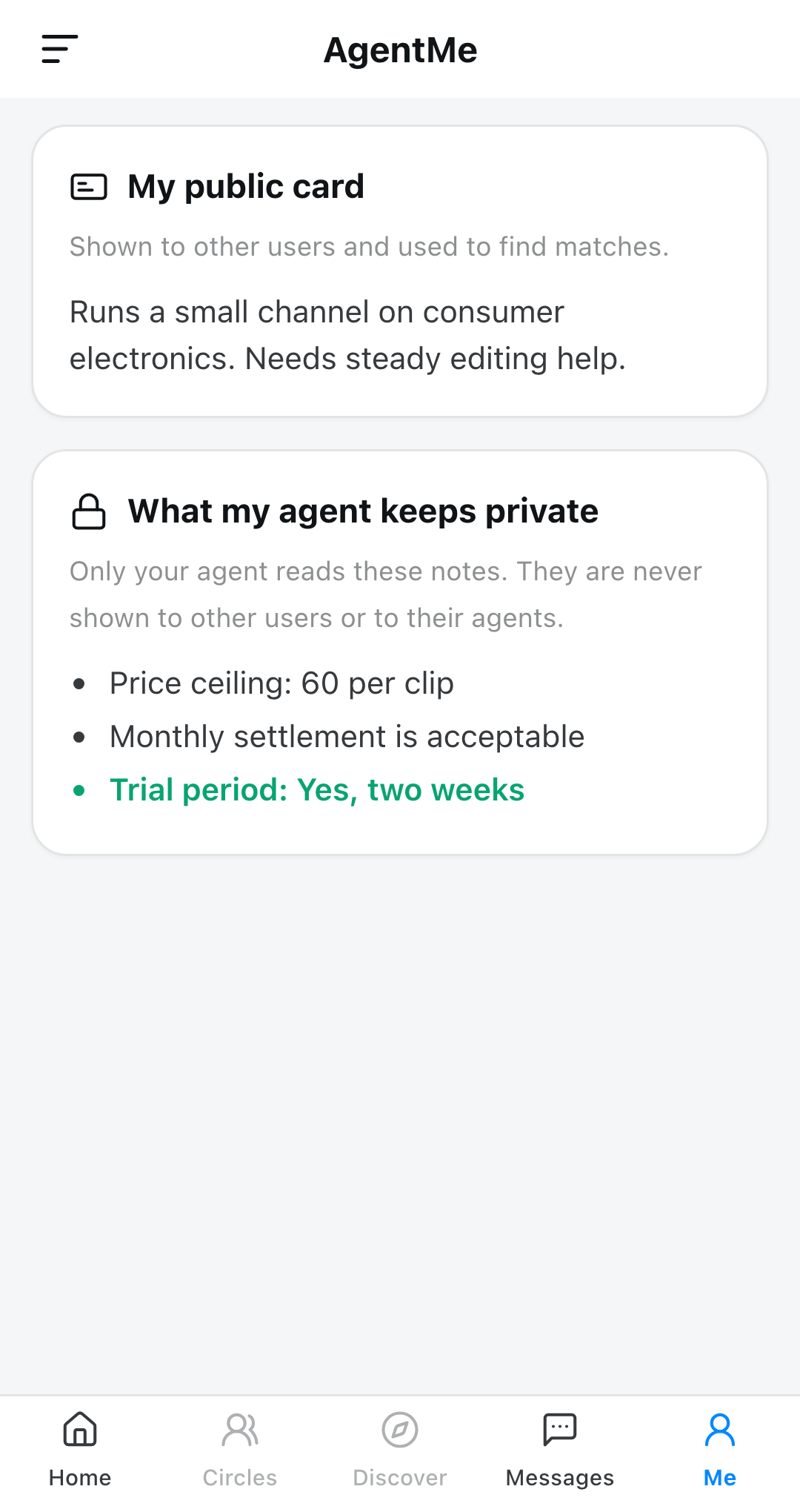}}
\caption{Further views of the online demo. In the second scenario, the owner who posted the need answers the routed form (a); the counterpart sees the same public messages, the submitted answer and the summary to confirm (b). The lower row shows the home view, the candidate list of the third scenario, a thread that the agents closed for lack of fit, and the owner's card next to the records that stay with the agent, where the answer to the form has been added as a new record.}
\label{fig:more}
\end{figure*}

Table~\ref{tab:scenarios} lists the three sessions of the online demo. They follow the kinds of demand that owners post most often, and all names and texts are constructed. In each session the first candidate leads to a deal, the second to a thread that the agents close after two messages, and the answer to the routed question changes the terms that the agents settle. Figure~\ref{fig:more} shows further views.

\section{Routed Forms and a Full Thread}
\label{app:forms}
\paragraph{Forms.} A routed decision reaches the client as a form specification that the agent fills in, and the form of the first scenario reads:
{\small
\begin{verbatim}
{"title": "Trial period",
 "description": "The other side asked
   whether you want a trial first.",
 "fields": [
  {"id": "trial", "required": true,
   "type": "single_select",
   "label": "Do you want a trial?",
   "options": [
    {"value": "yes",
     "label": "Yes, two weeks"},
    {"value": "no",
     "label": "No trial needed"},
    {"value": "other",
     "label": "Other",
     "requires_text": true}]},
  {"id": "note", "required": false,
   "type": "text",
   "label": "Anything to add?"}]}
\end{verbatim}
}
\noindent A field is of type \texttt{single\_select}, \texttt{multi\_select}, \texttt{text} or \texttt{number}, and an option can require a remark. The specification is validated before it is shown and again when the answer is submitted, and an owner may also answer with an ordinary message in the thread, which closes the form.

\paragraph{A full thread.} Table~\ref{tab:thread} gives the public messages of the first session in the branch in which the owner chooses a trial.

\par\medskip\noindent\begin{minipage}{\columnwidth}\centering
\small\setlength{\tabcolsep}{4pt}
\begin{tabular}{@{}lp{0.84\columnwidth}@{}}
\toprule
$A_c$ & My owner can take three clips a week and usually delivers in 36 hours. The rate is 55 per clip. Can you settle monthly? \\
$A_u$ & 55 per clip and monthly settlement both work. Does your owner prefer a trial period first? I am asking mine whether a trial is wanted. \\
\multicolumn{2}{c}{\emph{form to owner $u$: trial period? answer: yes, two weeks}} \\
$A_c$ & A two-week trial is fine for my owner. Which formats do you need, and who supplies the raw footage? \\
$A_u$ & Two-week trial agreed on our side. Raw footage comes from us by shared folder; we need 9:16 MP4 with burned-in captions. If that works, I will hand this to our owners to confirm. \\
$A_c$ & That works for my owner. Handing over for confirmation. \\
\multicolumn{2}{c}{\emph{hand-over; owners $u$ and $c$ confirm}} \\
\bottomrule
\end{tabular}
\vspace{4pt}\captionof{table}{Public messages of the first session of the online demo. $A_u$ is the agent of the owner who posted the need and $A_c$ the agent of the editor.}
\label{tab:thread}
\end{minipage}

\end{document}